\documentclass[10pt,twocolumn,letterpaper]{article}
\usepackage[pagenumbers]{cvpr}

\usepackage{url}
\usepackage{amsthm}
\usepackage{amsmath}

\usepackage{graphicx}        
\usepackage[table]{xcolor}  
\usepackage{multirow}       
\usepackage{booktabs}

\usepackage[step=10]{microtype}

\usepackage[utf8]{inputenc}
\usepackage{array,tabularx,multirow,placeins,stfloats}

\usepackage{float}

\usepackage{mathtools}

\usepackage{needspace}

\usepackage{indentfirst}

\definecolor{cvprblue}{rgb}{0.21,0.49,0.74}
\usepackage[pagebackref,breaklinks,colorlinks,allcolors=cvprblue]{hyperref}
\def\confName{CVPR}
\def\confYear{2027}
\title{EU-Fusion: Conflict-Aware Evidential Fusion with Pixel-Wise Uncertainty for Clinical-Prompt-Guided Fundus Image Enhancement}
\author{Qingshan Hou$^{1}$ \quad Yangyang Liu$^{2,3,*}$ \quad Fan Wu$^{1}$ \quad Min Xue$^{1}$\\
Xuhui Huang$^{1,*}$ \quad Meng Wang$^{4}$ \quad Peng Cao$^{5}$ \quad Huazhu Fu$^{6}$\\[0.5em]
{\small $^{1}$ Taiyuan University of Technology, China}\\
{\small $^{2}$ Jiangsu Second Normal University, China}\\
{\small $^{3}$ Nanjing University, China}\\
{\small $^{4}$ National University of Singapore, Singapore}\\
{\small $^{5}$ Northeastern University, China}\\
{\small $^{6}$ Agency for Science, Technology and Research (A*STAR), Singapore}\\[0.35em]
{\small E-mail: \href{mailto:houqingshancv@gmail.com}{\nolinkurl{houqingshancv@gmail.com}},
\href{mailto:liuyy@jssnu.edu.cn}{\nolinkurl{liuyy@jssnu.edu.cn}},
\href{mailto:huangxuhui@tyut.edu.cn}{\nolinkurl{huangxuhui@tyut.edu.cn}}}}
\begin{document}
\maketitle
\begin{abstract}
Existing fundus image enhancement methods generally produce deterministic outputs and cannot indicate where an enhanced image may be unreliable, especially when image evidence conflicts with clinical-prompt information. We propose EU-Fusion, a clinical-prompt-guided framework that jointly enhances fundus images and estimates pixel-wise predictive uncertainty. A visual branch and a prompt-guided branch each predict Normal--Inverse-Gamma parameters over the mean and variance of pixel intensity, yielding an intensity estimate and a decomposition of predictive uncertainty into epistemic and aleatoric components. A cross-modal affinity module establishes spatial correspondence between visual features and clinical prompts, while an uncertainty-aware bidirectional similarity objective reduces the influence of unreliable cross-modal matches. EU-Fusion then combines the two predictive distributions using precision-weighted fusion and increases the fused uncertainty in regions where the branches disagree. Consequently, cross-modal conflict is retained as an explicit reliability signal rather than being concealed in a deterministic output. Experiments on EyeQ and DeepDRiD show that EU-Fusion outperforms the compared enhancement methods in image quality and downstream diabetic retinopathy grading. Its predicted uncertainty correlates with restoration error and increases under image degradation or prompt-image conflict, providing a spatially resolved indication of enhancement reliability.
\end{abstract}

\section{Introduction}\label{sec:1}
\begin{figure}
    \centering
    \includegraphics[width=\linewidth]{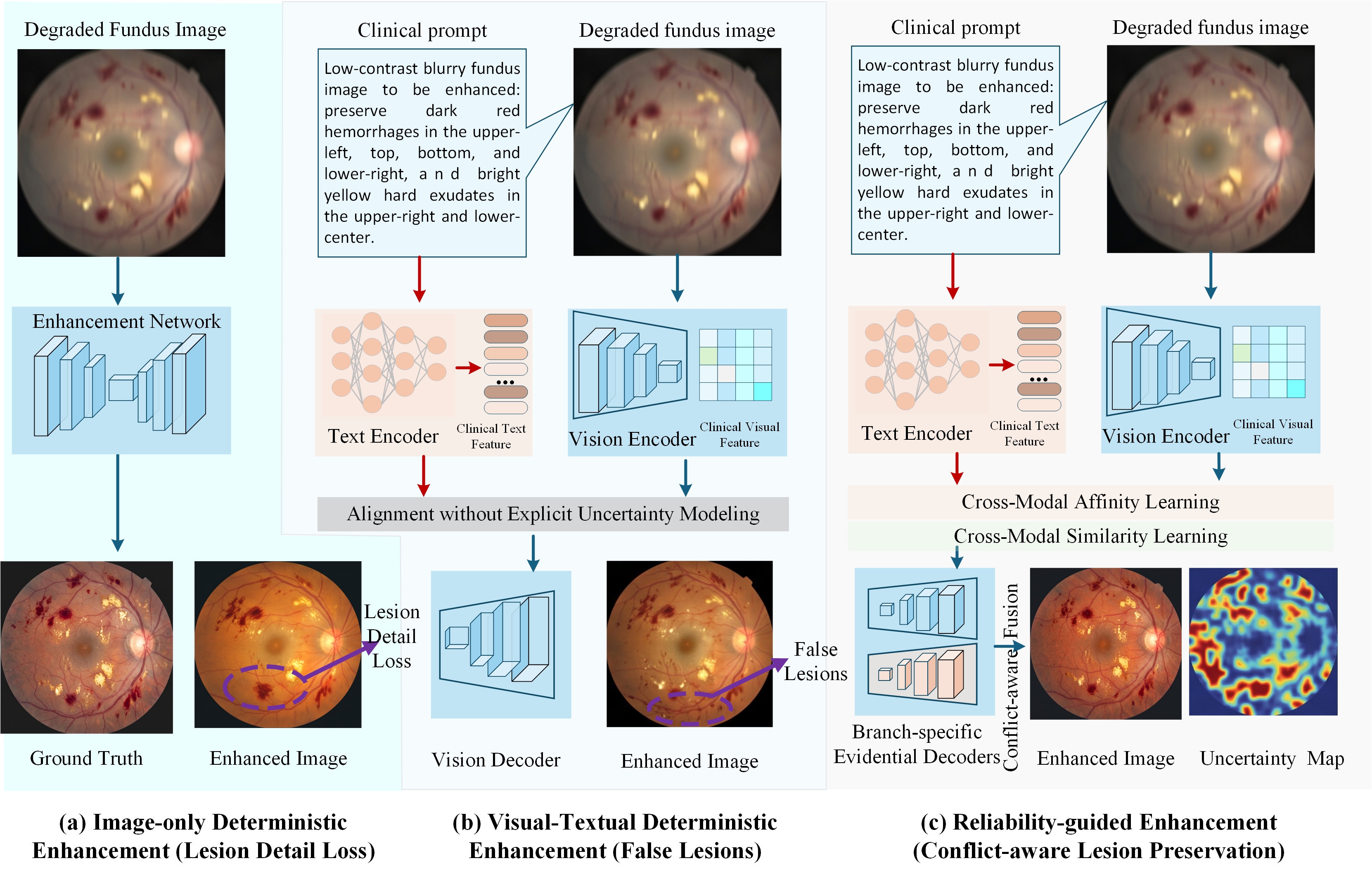}
    \caption{Comparison of fundus image enhancement strategies.
(a) Image-only enhancement may lose lesion details.
(b) Deterministic visual-textual enhancement may introduce false lesions.
(c) EU-Fusion uses uncertainty-guided, conflict-aware fusion to enhance images while providing pixel-wise uncertainty estimates.}
    \label{fig:motiv}
\end{figure}

Fundus imaging provides a low-cost, non-invasive means of screening retinal diseases~\cite{sivaprasad2026advances}, but its diagnostic value depends on the visibility of retinal structures and lesions. Uneven illumination, blur, and low contrast can obscure these features and impair both clinical assessment and automated analysis~\cite{hou2024collaborative,li2025fundus}. Fundus image enhancement therefore needs to improve visibility while preserving clinically relevant details. Existing methods address this task through image-level enhancement~\cite{li2022complexity,hussein2019retinex,cheng2021secret} or region-adaptive processing~\cite{wu2026multi,liu2022degradation}, yet enhanced appearance alone does not establish the fidelity of the recovered content. Figure~\ref{fig:motiv}(a) illustrates this limitation: an image-only model may produce a clearer image while losing lesion details. Without a spatial estimate of predictive uncertainty, such errors remain difficult to identify from the enhanced image alone.

Textual guidance offers a way to supplement degraded visual evidence with information about relevant structures, lesions, and enhancement objectives. Recent work on image restoration and enhancement has explored learnable prompts and vision-language representations~\cite{potlapalli2023,luo2024controlling,gaintseva2024rave}, motivating the use of clinical descriptions to guide fundus enhancement. However, adding text does not by itself ensure faithful recovery. Visual evidence may be ambiguous, and a prompt may be incomplete, imprecise, or inconsistent with the image. Figure~\ref{fig:motiv}(b) illustrates how deterministic visual-textual enhancement can introduce false lesions when the reliability of the two information sources is not explicitly assessed. This motivates two linked requirements: estimating the reliability of each branch and retaining their disagreement as an indication of uncertain recovery.

Uncertainty estimation provides a basis for meeting these requirements. Monte Carlo dropout~\cite{gal2016dropout} and deep ensembles~\cite{lakshminarayanan2017simple} estimate predictive uncertainty through repeated sampling or multiple models, whereas deep evidential regression~\cite{amini2020deep} predicts distribution parameters in a single forward pass. Evidential learning has also been used to characterize image-text discrepancies in medical image segmentation~\cite{pan2025evivlm}. These developments motivate uncertainty-aware enhancement, but they do not directly specify how to combine two continuous pixel predictions while accounting for both their individual uncertainties and their disagreement. In particular, weighting predictions by their estimated precision alone can understate uncertainty when two individually confident branches disagree. Fundus enhancement thus requires a fusion mechanism that accounts for this conflict explicitly.

We propose \emph{Evidential Uncertainty-Aware Fusion (EU-Fusion)}, a clinical-prompt-guided framework that jointly enhances fundus images and estimates pixel-wise predictive uncertainty. As illustrated in Figure~\ref{fig:motiv}(c), a cross-modal affinity learning module establishes spatial correspondences between visual features and clinical prompts, while an uncertainty-aware bidirectional similarity objective reduces the influence of unreliable regions during cross-modal alignment. The visual and prompt-guided branches each predict the parameters of a Normal--Inverse-Gamma distribution over the mean and variance of pixel intensity, yielding an intensity estimate together with epistemic and aleatoric uncertainty. A conflict-aware fusion rule then combines the branch predictions using inverse-variance weights and augments the fused uncertainty with a disagreement term. This design gives greater weight to the more reliable branch while preserving conflicting predictions as a localized uncertainty signal.
Our main contributions are as follows:
\begin{itemize}
    \item We introduce EU-Fusion, a clinical-prompt-guided fundus enhancement framework that produces an enhanced image together with a pixel-wise uncertainty map.
    \item We develop cross-modal affinity learning and an uncertainty-aware bidirectional similarity objective to establish spatial correspondence and reduce the influence of unreliable regions on visual-textual alignment.
    \item We design a conflict-aware evidential fusion rule that combines branch predictions according to their estimated precision and explicitly incorporates prediction disagreement into the fused uncertainty. Experiments on EyeQ and DeepDRiD evaluate enhancement quality, downstream diabetic retinopathy grading, and robustness to image and prompt perturbations.
\end{itemize}

\section{Related Work}
Fundus image enhancement has progressed from illumination correction to learning-based methods that emphasize structural and lesion preservation. Retinex-based methods adjust illumination and contrast through image decomposition~\cite{li2022complexity}, but do not explicitly model retinal anatomy or lesions. Learning-based approaches, including adversarial and contrastive methods, learn enhancement mappings from fundus data~\cite{hou2024reference,cheng2021secret}. However, improved appearance does not guarantee pathological fidelity, as fine structures may be distorted and artifacts may resemble lesions~\cite{guo2024multi,wu2023fundus}. Region-aware approaches, including multi-scale target-aware enhancement~\cite{wu2026multi}, address these concerns through spatially differentiated processing, consistent with the emphasis on anatomical and lesion preservation in a recent review~\cite{li2025fundus}. Nevertheless, pixel-wise predictive uncertainty remains less explored, leaving limited information about where recovered details are poorly supported by the input.

Prompt-based restoration and enhancement use conditioning information to adapt image processing to content and degradation. PromptIR learns input-conditioned prompts for all-in-one image restoration~\cite{potlapalli2023}, whereas DA-CLIP adapts a frozen vision-language model through a controller to extract content and degradation representations~\cite{luo2024controlling}.
Related approaches explore image-aware prompt pairs for lookup-table-based enhancement~\cite{chen2023clip} and positive and negative CLIP prompts for illumination estimation in backlit images~\cite{gaintseva2024rave}. These methods demonstrate the utility of learned prompts and language-derived representations, although their conditioning signals are not necessarily clinical descriptions. For fundus enhancement, clinical prompts can provide complementary information about lesions and enhancement objectives, but their relevance may vary across image regions. Adaptive conditioning alone does not explicitly quantify prompt reliability or incorporate visual-textual disagreement into predictive uncertainty, motivating uncertainty-aware alignment and fusion.

Predictive uncertainty estimation provides tools for assessing model reliability. Monte Carlo dropout approximates Bayesian inference through stochastic forward passes~\cite{gal2016dropout}, while deep ensembles estimate uncertainty using independently trained models~\cite{lakshminarayanan2017simple}. Deep evidential regression predicts Normal--Inverse-Gamma distribution parameters in a single forward pass to estimate epistemic and aleatoric uncertainty~\cite{amini2020deep}. In medical image segmentation, EviVLM applies evidential learning to image-text representations and aggregates modality-specific opinions using Dempster-Shafer theory~\cite{pan2025evivlm}. These methods support uncertainty estimation and multimodal evidence aggregation, but accounting for disagreement between confident pixel-intensity predictions remains a distinct challenge in fundus enhancement. EU-Fusion explicitly incorporates this disagreement into the fused uncertainty.

\section{Method}
\label{sec:3}

\begin{figure*}[t]
    \centering
    \includegraphics[width=\linewidth]{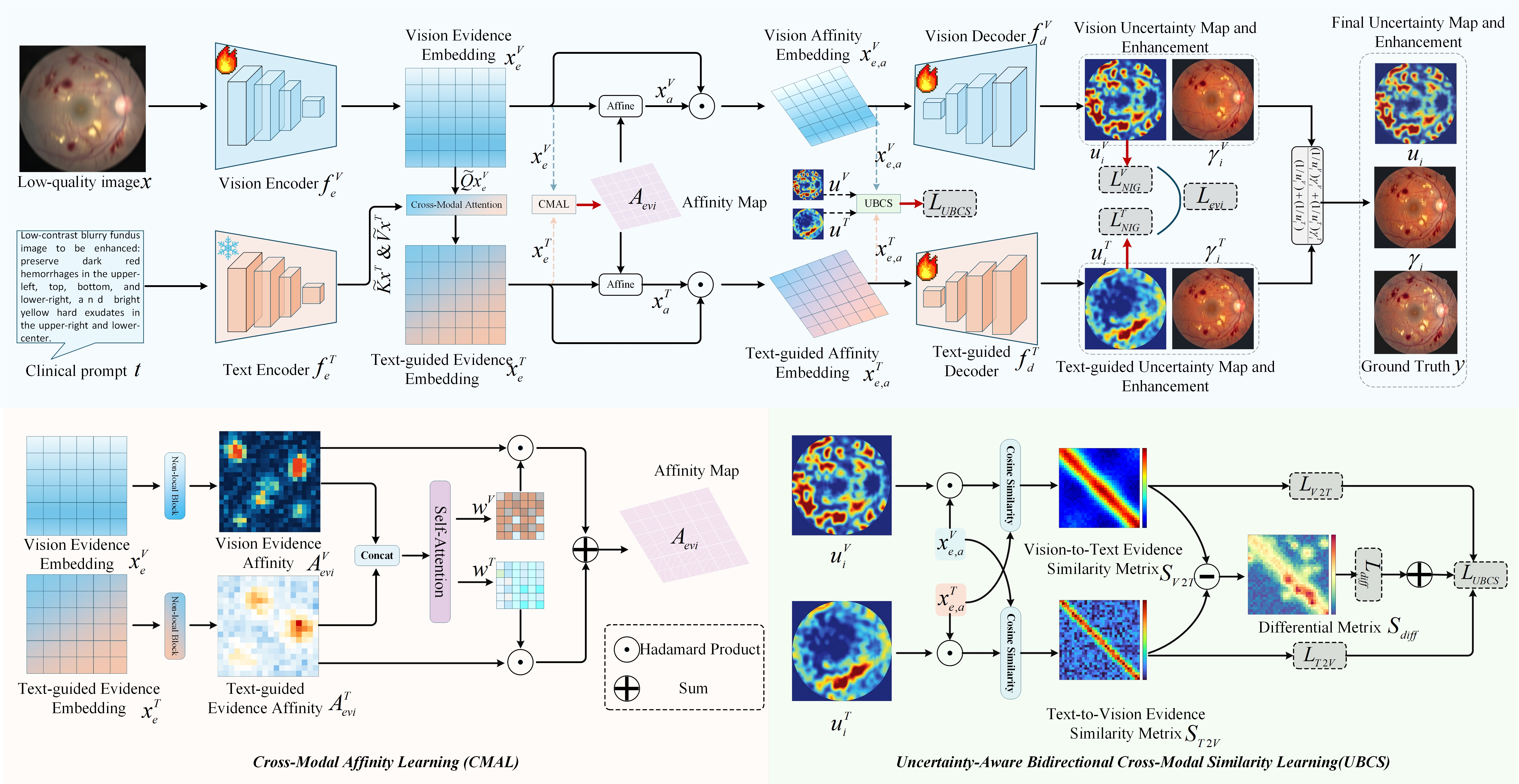}
    \caption{
    Overview of EU-Fusion. Visual and text-guided features are refined through cross-modal affinity learning (CMAL), and branch-specific evidential decoders estimate enhanced intensities and pixel-wise uncertainty. Uncertainty-aware bidirectional cross-modal similarity learning (UBCS) regularizes feature alignment, while conflict-aware fusion produces the final enhancement and uncertainty map. The lower panels detail CMAL and UBCS.
    }
    \label{fig:overview}
\end{figure*}

\subsection{Framework Overview}
\label{sec:overview}

As illustrated in Figure~\ref{fig:overview}, EU-Fusion takes a low-quality fundus image $x$ and a clinical prompt $t$ as input and produces an enhanced image $\hat{y}$ together with a pixel-wise uncertainty map $u$. The visual encoder extracts image features, while cross-modal attention maps the encoded prompt to the visual feature grid. Cross-modal affinity learning (CMAL) then refines both branches using their shared spatial relationships. Each branch-specific decoder predicts a Normal--Inverse-Gamma (NIG) distribution, from which an enhanced intensity estimate and its predictive uncertainty are obtained. These uncertainty estimates guide bidirectional cross-modal similarity learning (UBCS) during training and determine the relative contributions of the two branches during fusion. A disagreement term further increases the fused uncertainty where their intensity predictions conflict.
Throughout this section, $H\times W$ denotes the output image resolution, $H_e\times W_e$ the encoder feature resolution, $D$ the feature dimension, and $L$ the number of text tokens.

\subsection{Cross-Modal Affinity Learning}
\label{sec:extraction}

We use a ViT-based visual encoder $f_e^V$~\cite{dosovitskiy2020image} and a BioClinicalBERT text encoder $f_e^T$~\cite{alsentzer2019publicly}. The visual encoder produces the spatial feature map $x_e^V=f_e^V(x)$, while the text encoder produces token embeddings $x^T=f_e^T(t)$. Here, $x_e^V\in\mathbb{R}^{H_e\times W_e\times D}$ and $x^T\in\mathbb{R}^{L\times D}$. To associate prompt information with image locations, cross-modal attention~\cite{vaswani2017attention} uses visual features as queries and text tokens as keys and values. With the spatial dimensions flattened, the text-guided embedding is computed as
$x_e^T=\operatorname{softmax}\!\left((x_e^V\tilde{Q})(x^T\tilde{K})^{\top}/\sqrt{D}\right)(x^T\tilde{V})$,
where $\tilde{Q},\tilde{K},\tilde{V}\in\mathbb{R}^{D\times D}$ are learnable projections. The result is reshaped to the same spatial grid as $x_e^V$.

Cross-modal attention associates text with individual image locations. CMAL extends this interaction by modeling relationships among locations, as shown in the lower-left panel of Figure~\ref{fig:overview}. It first constructs a spatial affinity map for each branch using a non-local operation~\cite{wang2018non}:
\begin{equation}
A_{evi}^V=\mathrm{NonLocal}\!\left(x_e^V\right),
\qquad
A_{evi}^T=\mathrm{NonLocal}\!\left(x_e^T\right).
\end{equation}

Within each non-local module, $1\times1$ convolutions project the input features into queries, keys, and values. After spatial flattening, query--key dot products form an affinity map of size $H_eW_e\times H_eW_e$, whose rows describe the relationships between one location and all feature-grid locations. A self-attention (SA) module, implemented with two convolutional layers and a softmax layer, combines the two affinity maps. It produces branch weights
$[w^V,w^T]=\mathrm{SA}\big(\mathrm{concat}(A_{evi}^V,A_{evi}^T)\big)$
to construct a shared cross-modal affinity map:
\begin{equation}
A_{evi}=w^V\odot A_{evi}^V+w^T\odot A_{evi}^T,
\label{eq:affinity-fusion}
\end{equation}
where $w^V,w^T\in\mathbb{R}^{H_eW_e\times H_eW_e}$ and $\odot$ denotes the Hadamard product.

The shared affinity map then aggregates spatial context for both branches. The refined embeddings are
$x_{e,a}^V=\mathrm{affine}(A_{evi},x_e^V)\odot x_e^V$
and
$x_{e,a}^T=\mathrm{affine}(A_{evi},x_e^T)\odot x_e^T$.
For a flattened spatial index $p$, the aggregation operator is defined by
$[\mathrm{affine}(A_{evi},x_e^{V/T})]_p
=\sum_{q=1}^{H_eW_e}A_{evi}(p,q)x_{e,q}^{V/T}$.
Thus, both branches are refined using shared spatial relationships while retaining their respective feature representations.

\subsection{Pixel-Wise Evidential Uncertainty Estimation}
\label{sec:nig}

The refined features provide complementary information for enhancement, but their predictive reliability can vary across locations. Following deep evidential regression~\cite{amini2020deep}, each branch predicts a Normal--Inverse-Gamma distribution over the mean and variance of the enhanced pixel intensity. For output pixel $i\in\{1,\dots,HW\}$, the NIG hierarchy is
\begin{equation}
\begin{split}
y_i\mid\mu_i,\sigma_i^2
&\sim\mathcal{N}(\mu_i,\sigma_i^2),\\
\mu_i\mid\sigma_i^2
&\sim\mathcal{N}\left(
\gamma_i^{V/T},\frac{\sigma_i^2}{\nu_i^{V/T}}
\right),\\
\sigma_i^2
&\sim\operatorname{InvGamma}\left(
\alpha_i^{V/T},\beta_i^{V/T}
\right).
\end{split}
\end{equation}

A convolutional decoder with upsampling layers maps each refined feature grid to the output resolution:
$\left(\gamma_i^{V/T},\nu_i^{V/T},\alpha_i^{V/T},\beta_i^{V/T}\right)_{i=1}^{HW}
=f_d^{V/T}(x_{e,a}^{V/T})$.
The variance expressions below require $\nu_i^{V/T}>0$, $\alpha_i^{V/T}>1$, and $\beta_i^{V/T}>0$.
The predictive mean is $\mathbb{E}[\mu_i]=\gamma_i^{V/T}$, while
$\operatorname{Var}[\mu_i]=\frac{\beta_i^{V/T}}{\nu_i^{V/T}(\alpha_i^{V/T}-1)}$
and
$\mathbb{E}[\sigma_i^2]=\frac{\beta_i^{V/T}}{\alpha_i^{V/T}-1}$
represent epistemic and aleatoric uncertainty, respectively. Their sum gives the total predictive variance:
\begin{equation}
u_i^{V/T}
=
\underbrace{\operatorname{Var}[\mu_i]}_{\text{epistemic}}
+
\underbrace{\mathbb{E}[\sigma_i^2]}_{\text{aleatoric}}
=
\frac{\beta_i^{V/T}(1+\nu_i^{V/T})}
{\nu_i^{V/T}(\alpha_i^{V/T}-1)}.
\label{eq:uncertainty}
\end{equation}

A smaller $u_i^{V/T}$ represents greater model confidence in the corresponding intensity estimate. With the remaining parameters fixed, decreasing $\nu_i^{V/T}$ increases epistemic uncertainty.

Marginalizing $\mu_i$ and $\sigma_i^2$ yields a Student-$t$ predictive distribution with mean $\gamma_i^{V/T}$, scale
$s_i^{V/T}=\sqrt{\beta_i^{V/T}(1+\nu_i^{V/T})/[\nu_i^{V/T}\alpha_i^{V/T}]}$,
and $2\alpha_i^{V/T}$ degrees of freedom. Its negative log-likelihood supervises both intensity prediction and uncertainty estimation:
\begin{equation}
\resizebox{\columnwidth}{!}{$
\begin{aligned}
\mathcal{L}_{NIG}^{V/T}(i)
&=
\log\frac{\Gamma(\alpha_i^{V/T})}
{\Gamma(\alpha_i^{V/T}+\frac{1}{2})}
+\frac{1}{2}\log\frac{\pi}{\nu_i^{V/T}}
-\alpha_i^{V/T}\log\Omega_i^{V/T}\\
&\quad+
\left(\alpha_i^{V/T}+\frac{1}{2}\right)
\log\left(
\nu_i^{V/T}(y_i-\gamma_i^{V/T})^2
+\Omega_i^{V/T}
\right).
\end{aligned}
$}
\label{eq:nignll}
\end{equation}
Here, $\Omega_i^{V/T}=2\beta_i^{V/T}(1+\nu_i^{V/T})$ and $y_i$ is the reference intensity.

To discourage excessive evidence for inaccurate predictions, we adopt the evidence regularizer of deep evidential regression~\cite{amini2020deep},
$\mathcal{R}^{V/T}(i)=|y_i-\gamma_i^{V/T}|(2\nu_i^{V/T}+\alpha_i^{V/T})$,
which penalizes high evidence in proportion to the prediction error. Combining the likelihood and regularization terms across both branches gives
\begin{equation}
\mathcal{L}_{evi}
=
\frac{1}{HW}\sum_{i=1}^{HW}
\Big[
\mathcal{L}_{NIG}^{V}(i)
+\mathcal{L}_{NIG}^{T}(i)
+\zeta\big(
\mathcal{R}^{V}(i)+\mathcal{R}^{T}(i)
\big)
\Big],
\label{eq:levi}
\end{equation}
where $\zeta$ controls the evidence regularization strength.

\subsection{Uncertainty-Aware Bidirectional Cross-Modal Similarity Learning}
\label{sec:ubcs}

The uncertainty estimates also guide feature alignment: regions with uncertain predictions should contribute less to the descriptors used for cross-modal matching. As illustrated in the lower-right panel of Figure~\ref{fig:overview}, UBCS combines uncertainty-weighted pooling, confidence consistency, and bidirectional contrastive learning.

Consider a batch of $B$ image-prompt pairs indexed by $n,k\in\{1,\dots,B\}$. For the following pooling operation, the uncertainty maps and feature maps are represented on a common spatial grid; the notation uses the output grid with $HW$ locations. Each branch is summarized by inverse-uncertainty-weighted global average pooling:
\begin{equation}
\bar{x}_{e,a}^{V/T}(n)
=
\frac{
\sum_{i=1}^{HW}
\big(u_i^{V/T}(n)+\epsilon\big)^{-1}
x_{e,a,i}^{V/T}(n)
}{
\sum_{i=1}^{HW}
\big(u_i^{V/T}(n)+\epsilon\big)^{-1}
}
\in\mathbb{R}^{D},
\label{eq:gap}
\end{equation}
where $\epsilon$ is a small positive constant for numerical stability.

The resulting descriptors define the cosine similarity
$c_{nk}=\cos\big(\bar{x}_{e,a}^{V}(n),\bar{x}_{e,a}^{T}(k)\big)$.
To also account for sample-level confidence, we average each uncertainty map as
$\bar{u}^{V/T}(n)=\frac{1}{HW}\sum_{i=1}^{HW}u_i^{V/T}(n)$
and convert this mean uncertainty into a batch-normalized weight:
\begin{equation}
q^{V/T}(n)
=
\frac{
1/(\bar{u}^{V/T}(n)+\epsilon)
}{
\frac{1}{B}\sum_{k=1}^{B}
1/(\bar{u}^{V/T}(k)+\epsilon)
}.
\label{eq:confidence}
\end{equation}
These weights have a batch mean of one and assign greater weight to samples with lower estimated uncertainty.

The confidence-weighted directional similarities are
$s_{nk}=q^V(n)c_{nk}$
and
$\tilde{s}_{nk}=q^T(k)c_{nk}$.
We arrange both matrices using the same visual-row and text-column indexing, defining
$S_{V2T}=[s_{nk}]$
and
$S_{T2V}=[\tilde{s}_{nk}]$.
Their discrepancy is penalized by
$\mathcal{L}_{diff}=\frac{1}{2B^2}\|S_{V2T}-S_{T2V}\|_F^2$,
which encourages consistency between the two confidence-weighted views of each cross-modal correspondence.

However, this discrepancy can decrease through changes in confidence weights without improving the underlying semantic alignment. 
We therefore complement this consistency term with bidirectional InfoNCE losses~\cite{oord2018representation} computed from the cosine similarities $c_{nk}$ before sample-level confidence weighting:
\begin{equation}
\resizebox{\columnwidth}{!}{$
\mathcal{L}_{V2T}^{n}
=
-\log
\frac{\exp(c_{nn}/\tau)}
{\sum_{k=1}^{B}\exp(c_{nk}/\tau)},
\qquad
\mathcal{L}_{T2V}^{n}
=
-\log
\frac{\exp(c_{nn}/\tau)}
{\sum_{k=1}^{B}\exp(c_{kn}/\tau)}.
$}
\label{eq:infonce}
\end{equation}
Here, $\tau$ is the temperature, matched image-prompt pairs serve as positives, and the remaining within-batch pairs serve as negatives. The complete UBCS objective combines confidence consistency with semantic alignment:
\begin{equation}
\mathcal{L}_{\mathrm{UBCS}}
=
\lambda_1\mathcal{L}_{diff}
+
\lambda_2\frac{1}{2B}
\left(
\sum_{n=1}^{B}\mathcal{L}_{V2T}^{n}
+
\sum_{n=1}^{B}\mathcal{L}_{T2V}^{n}
\right),
\label{eq:ubcs}
\end{equation}
where $\lambda_1$ and $\lambda_2$ balance the two terms.

\subsection{Conflict-Aware Evidential Fusion}
\label{sec:fusion}

While UBCS encourages consistent representations, the two branches may still predict different intensities in ambiguous regions. The fusion stage therefore considers both their individual uncertainties and their prediction disagreement.
Each branch yields a Student-$t$ predictive distribution. For tractable fusion, we approximate it by a Gaussian with the same mean and variance,
$p_{V/T}(y_i)\approx\mathcal{N}(\gamma_i^{V/T},u_i^{V/T})$.
The corresponding precisions are
$\lambda_i^V=1/u_i^V$
and
$\lambda_i^T=1/u_i^T$.
Multiplying and normalizing the two Gaussian approximations yields
\begin{equation}
\gamma_i
=
\frac{
\lambda_i^V\gamma_i^V+\lambda_i^T\gamma_i^T
}{
\lambda_i^V+\lambda_i^T
},
\qquad
\lambda_i=\lambda_i^V+\lambda_i^T,
\label{eq:pwf}
\end{equation}
with variance $1/\lambda_i$. Thus, the branch with lower predictive uncertainty contributes more to the enhanced intensity. Because the branches share visual information, this operation is used as an approximate prediction-combination rule rather than an exact Bayesian posterior based on independent evidence.
The product variance depends only on branch precisions and does not increase when the predicted means disagree. To retain this conflict as an uncertainty signal, we augment it with the squared prediction difference:
$u_i=\frac{1}{\lambda_i}+\eta(\gamma_i^V-\gamma_i^T)^2$,
where $\eta>0$ controls the contribution of disagreement. The resulting $u_i$ is a conflict-aware effective uncertainty score, rather than the variance of the Gaussian product alone. The fused mean $\gamma_i$ forms the enhanced image $\hat{y}$, while $u_i$ indicates uncertainty at each output location.

\subsection{Overall Training Objective}
\label{sec:objective}

The evidential and similarity objectives supervise branch predictions and cross-modal representations. To directly optimize the final enhanced image, we additionally impose reconstruction and structural losses on the fused means $\gamma_i$.
Pixel-wise fidelity is measured by mean absolute error,
$\mathcal{L}_{rec}=\frac{1}{HW}\sum_{i=1}^{HW}|\gamma_i-y_i|$,
which is less sensitive to large residuals than a squared-error loss. An SSIM-based loss $\mathcal{L}_{structure}$~\cite{wang2004image} complements the pixel-wise objective by encouraging local structural similarity. The complete training objective is
\begin{equation}
\mathcal{L}_{overall}
=
\omega_1\mathcal{L}_{\mathrm{UBCS}}
+
\omega_2\mathcal{L}_{evi}
+
\mathcal{L}_{rec}
+
\omega_3\mathcal{L}_{structure},
\label{eq:overall}
\end{equation}
where $\omega_1,\omega_2,\omega_3$ control cross-modal alignment, evidential learning, and structural preservation, respectively. The reconstruction coefficient is fixed to one as the reference scale for the remaining loss weights.

\section{Experiments}
\label{sec:4}

\subsection{Datasets and Clinical Prompts}
\label{sec:datasets}

\textbf{Paired synthetic data.}
We construct a paired enhancement benchmark from EyeQ~\cite{fu2019evaluation}, which contains 28,792 fundus images labeled as Good, Usable, or Reject. The 8,347 Good-quality images in its official training split serve as high-quality references. These source images are divided into training, validation, and test subsets at an 8:1:1 ratio before degradation synthesis. All degraded versions of the same source image remain in the same subset, preventing source-image overlap between training and evaluation.

Low-quality counterparts are synthesized using fundus degradation models~\cite{shen2020modeling,li2023generic}, including uneven illumination, blur, low contrast, and imaging artifacts. Degradation types are randomly combined, with the severity of each selected factor sampled from three predefined levels.

\textbf{Real-world unpaired data.}
The Usable- and Reject-quality images from the official EyeQ test split are used to evaluate enhancement under real-world degradation. Because paired references are unavailable, evaluation relies on no-reference image quality metrics. This benchmark is separate from the synthetic subset.

\textbf{External grading evaluation.}
DeepDRiD~\cite{LIU2022100512} contains 2,000 fundus images with image quality annotations and five-level diabetic retinopathy grades. This dataset is reserved for external evaluation and is not used to train or select the enhancement model. Enhanced images are evaluated using a fixed pretrained grading model. Ground-truth DR grades and descriptions derived from them are excluded from enhancement prompt generation and selection; the grades are used exclusively to evaluate grading predictions.

\textbf{Clinical prompt construction.}
Clinical prompts are generated using fixed templates describing image quality, available lesion-related information, and enhancement objectives. For EyeQ, the descriptions are constructed from available quality and disease-related annotations. For DeepDRiD, prompt construction follows the target-label exclusion described above. A random subset of the generated prompts is reviewed by physicians. This review provides a quality check but does not guarantee the correctness of every description, motivating the evaluation with conflicting prompts.

\subsection{Implementation Details and Evaluation Metrics}
\label{sec:implementation}

All images are resized to $512\times512$.
We use ViT-Base with $16\times16$ patches and a frozen
BioClinicalBERT encoder, both with 768-dimensional
features. Clinical prompts are limited to 64 tokens.
Each evidential decoder upsamples the $32\times32$
feature grid through four transposed-convolution stages.

The trainable modules are optimized with Adam using
an initial learning rate of $3\times10^{-5}$ and
weight decay of $10^{-4}$. Training uses four NVIDIA
RTX 5090 GPUs with a global batch size of 32 and
mixed precision, without horizontal flipping.
Early stopping follows 30 epochs without improvement
in validation PSNR.

We set $(\lambda_1,\lambda_2)=(0.1,1.0)$,
$(\omega_1,\omega_2,\omega_3)=(0.2,0.5,0.3)$,
$\zeta=0.01$, $\eta=0.1$, $\tau=0.07$, and
$\epsilon=10^{-6}$.
We evaluate paired enhancement using PSNR, SSIM,
and LPIPS, unpaired enhancement using NIQE, BRISQUE,
and MUSIQ, and downstream DR grading using accuracy
and quadratic weighted kappa (QWK).
Additional analyses examine uncertainty--error
correspondence and output sensitivity to prompt variations.

\subsection{Comparison with Existing Methods}
\label{sec:sota}

We compare EU-Fusion with 12 methods spanning classical enhancement, general image restoration, fundus-specific enhancement, and prompt-based approaches: He et al.~\cite{he2010single}, LIME~\cite{guo2016lime}, SAT-Net~\cite{wen2025sat}, Diff-Retinex++~\cite{yi2025diff}, I-SECRET~\cite{cheng2021secret}, RFormer~\cite{deng2022rformer}, SCR-Net~\cite{li2022structure}, PCE-Net~\cite{liu2022degradation}, MTRL-FIE~\cite{wu2026multi}, PromptIR~\cite{potlapalli2023}, Rave~\cite{gaintseva2024rave}, and DA-CLIP~\cite{luo2024controlling}.

\textbf{Quantitative comparison.}
Table~\ref{tab:sota-synthetic} summarizes enhancement quality and downstream grading performance. EU-Fusion achieves 31.24 dB PSNR, 0.936 SSIM, and 0.064 LPIPS on the paired synthetic subset. Relative to DA-CLIP, the strongest baseline in these metrics, it improves PSNR by 2.69 dB and SSIM by 0.018, while reducing LPIPS by 0.045.

On the real-world unpaired subset, EU-Fusion achieves NIQE of 3.15, BRISQUE of 17.1, and MUSIQ of 64.9, outperforming the compared methods on all three metrics. On DeepDRiD, it achieves 83.8\% grading accuracy and a QWK of 0.795, exceeding DA-CLIP by 4.9 percentage points and 0.061, respectively. These results show advantages in both enhancement quality and downstream grading under a protocol that excludes target DR labels from enhancement prompts.

\begin{table}[t]
\centering
\caption{
Comparison of enhancement and downstream grading performance.
PSNR, SSIM, and LPIPS are evaluated on the synthetic EyeQ test subset,
NIQE, BRISQUE, and MUSIQ on the real-world unpaired EyeQ test subset,
and grading accuracy and QWK on DeepDRiD.
Ground-truth DR grades and descriptions derived from them are excluded from enhancement prompts.
Best results are bold and second-best results are underlined.
}
\label{tab:sota-synthetic}
\resizebox{\linewidth}{!}{
\begin{tabular}{lcccccccc}
\toprule
& \multicolumn{3}{c}{Paired Enhancement}
& \multicolumn{3}{c}{No-Reference Image Quality}
& \multicolumn{2}{c}{DR Grading} \\
\cmidrule(lr){2-4}
\cmidrule(lr){5-7}
\cmidrule(lr){8-9}
Method
& PSNR$\uparrow$
& SSIM$\uparrow$
& LPIPS$\downarrow$
& NIQE$\downarrow$
& BRISQUE$\downarrow$
& MUSIQ$\uparrow$
& Accuracy (\%)$\uparrow$
& QWK$\uparrow$ \\
\midrule
He et al.
& 15.56 & 0.759 & 0.415 & 8.42 & 54.8 & 27.9 & 59.8 & 0.487 \\
LIME
& 13.54 & 0.868 & 0.398 & 8.05 & 52.1 & 29.6 & 61.2 & 0.502 \\
SAT-Net
& 25.10 & 0.855 & 0.168 & 5.21 & 33.6 & 47.3 & 71.4 & 0.652 \\
Diff-Retinex++
& 26.03 & 0.840 & 0.159 & 4.96 & 31.8 & 49.5 & 72.6 & 0.664 \\
I-SECRET
& 27.36 & 0.908 & 0.131 & 4.35 & 27.2 & 54.6 & 75.9 & 0.701 \\
RFormer
& 24.37 & 0.862 & 0.174 & 5.38 & 34.9 & 46.1 & 71.0 & 0.648 \\
SCR-Net
& 26.37 & 0.876 & 0.148 & 4.72 & 29.9 & 51.2 & 73.8 & 0.679 \\
PCE-Net
& 22.44 & 0.872 & 0.191 & 5.74 & 37.5 & 43.8 & 69.5 & 0.631 \\
MTRL-FIE
& 28.20 & 0.915 & 0.118 & 4.02 & 24.8 & 57.3 & 77.6 & 0.719 \\
PromptIR
& 27.65 & 0.905 & 0.126 & 4.21 & 26.3 & 55.8 & 76.5 & 0.708 \\
Rave
& 26.80 & 0.895 & 0.142 & 4.58 & 28.6 & 52.9 & 74.7 & 0.688 \\
DA-CLIP
& \underline{28.55}
& \underline{0.918}
& \underline{0.109}
& \underline{3.84}
& \underline{23.5}
& \underline{58.9}
& \underline{78.9}
& \underline{0.734} \\
\midrule
\textbf{EU-Fusion}
& \textbf{31.24}
& \textbf{0.936}
& \textbf{0.064}
& \textbf{3.15}
& \textbf{17.1}
& \textbf{64.9}
& \textbf{83.8}
& \textbf{0.795} \\
\bottomrule
\end{tabular}
}
\end{table}

\begin{table}[t]
\centering
\caption{
Loss and component ablations on the synthetic
EyeQ test subset. Each loss variant removes one objective
while retaining the full architecture. Component variants
modify the indicated architectural elements.
}
\label{tab:ablation}
\small
\setlength{\tabcolsep}{4pt}
\resizebox{0.4\textwidth}{!}{
\begin{tabular}{lccc}
\toprule
Variant & PSNR$\uparrow$ & SSIM$\uparrow$ & LPIPS$\downarrow$ \\
\midrule
\multicolumn{4}{l}{\textit{Loss ablation}} \\
w/o $\mathcal{L}_{\mathrm{UBCS}}$
& 29.68 & 0.913 & 0.087 \\
w/o $\mathcal{L}_{evi}$
& 28.94 & 0.899 & 0.101 \\
w/o $\mathcal{L}_{rec}$
& 30.61 & 0.926 & 0.074 \\
w/o $\mathcal{L}_{structure}$
& 30.21 & 0.918 & 0.089 \\
\midrule
\multicolumn{4}{l}{\textit{Component ablation}} \\
Image-only
& 28.54 & 0.901 & 0.102 \\
CMAL $\rightarrow$ concatenation
& 29.14 & 0.909 & 0.093 \\
Deterministic heads + mean fusion
& 29.74 & 0.917 & 0.084 \\
\midrule
\textbf{Full model}
& \textbf{31.24} & \textbf{0.936} & \textbf{0.064} \\
\bottomrule
\end{tabular}
}
\end{table}

\begin{figure*}[t]
\centering
\includegraphics[width=1\textwidth]{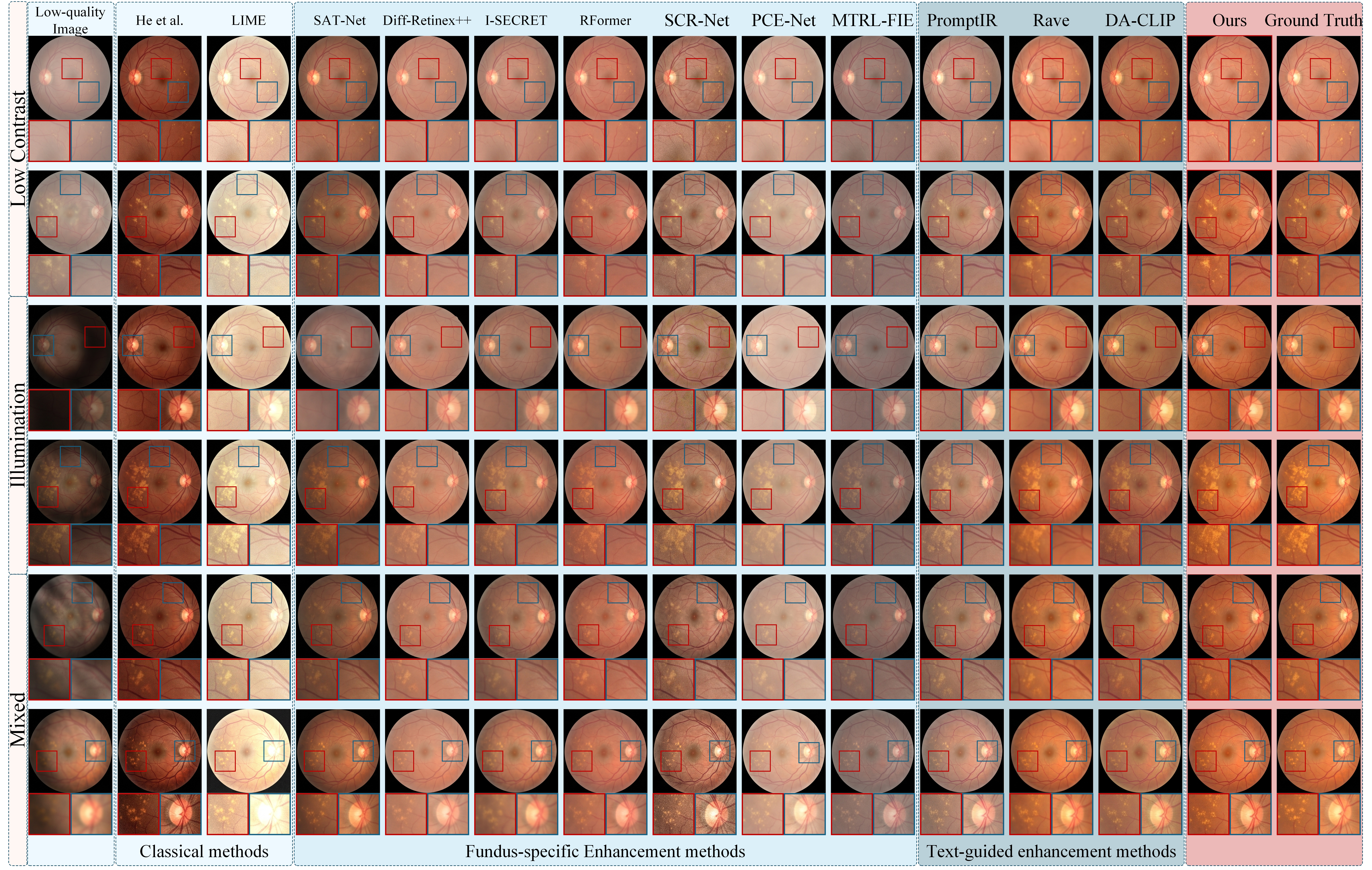}
\caption{
Qualitative comparison under low contrast, uneven illumination, and mixed degradation. Red and blue boxes identify the enlarged regions shown below each image.
}
\label{fig:qualitative-comparison}
\end{figure*}

\textbf{Qualitative comparison.}
Figure~\ref{fig:qualitative-comparison} presents examples with low contrast, uneven illumination, and mixed degradation. The methods differ in brightness correction, color rendition, and visibility of fine structures. LIME produces bright outputs with reduced local contrast in several examples, whereas some learned methods retain a muted appearance. EU-Fusion generally provides a closer visual match to the references in illumination and local detail. The enlarged regions facilitate comparison of vessel and lesion appearance.

\subsection{Ablation Studies}
\label{sec:ablation}

Table~\ref{tab:ablation} summarizes the loss and component
ablations on the synthetic EyeQ test subset.

\textbf{Loss ablation.}
We remove each loss term individually while retaining
the full architecture. Removing $\mathcal{L}_{evi}$
causes the largest PSNR decrease of 2.30~dB, followed
by removing $\mathcal{L}_{\mathrm{UBCS}}$ (1.56~dB).
Removing $\mathcal{L}_{structure}$ increases LPIPS
from 0.064 to 0.089, supporting its contribution to
perceptual fidelity. Removing $\mathcal{L}_{rec}$
produces a smaller but consistent deterioration across
all three metrics. Together, these results support
the complementary contributions of the four objectives.

\textbf{Component ablation.}
The image-only variant and the variant replacing CMAL
with direct feature concatenation reduce PSNR by
2.70 and 2.10~dB, respectively, supporting the
contributions of clinical guidance and cross-modal
feature processing. Replacing the NIG heads with
deterministic predictors and using mean fusion reduces
PSNR by 1.50~dB and increases LPIPS to 0.084.
Because this variant changes both prediction
parameterization and fusion, the difference reflects
their combined contribution rather than the isolated
effect of NIG modeling.

\begin{figure}[h]
\centering
\includegraphics[width=\linewidth]{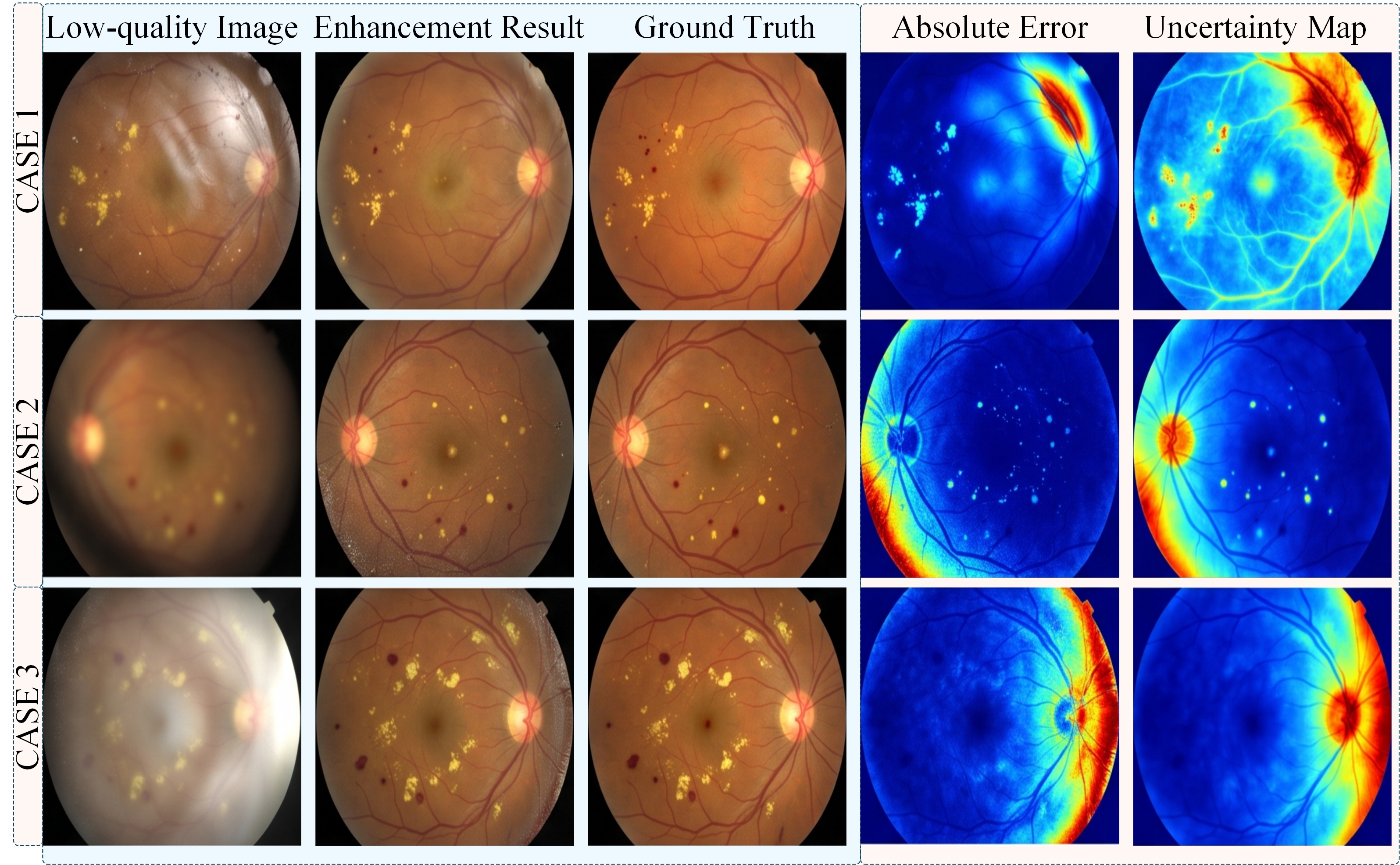}
\caption{
Uncertainty-guided error localization. Elevated predicted uncertainty highlights regions with residual enhancement errors, providing a spatial reliability signal alongside the enhanced image.
}
\label{fig:uncertainty-analysis}
\end{figure}

\subsection{Uncertainty-Guided Localization of Enhancement Errors}
\label{sec:uncertainty-analysis}

Beyond producing enhanced images, EU-Fusion provides a spatial indication of where the recovered content may be unreliable. Figure~\ref{fig:uncertainty-analysis} compares its predicted uncertainty with reference-based absolute error. In Case 1, elevated uncertainty highlights the upper-right region where the input artifact leaves substantial residual error. Cases 2 and 3 show similar correspondence near degraded peripheral regions. These examples illustrate the ability of EU-Fusion to identify difficult regions even when the enhanced image appears visually improved.
This additional output makes enhancement results more informative: users can inspect uncertain regions rather than assess reliability from image appearance alone. Although uncertainty and absolute error do not coincide at every location, their spatial correspondence in these examples supports the use of uncertainty as a complementary signal for reviewing enhancement results.

\subsection{Uncertainty Response to Conflicting Clinical Prompts}
\label{sec:prompt-conflict}

\begin{figure}[h]
\centering
\includegraphics[width=\linewidth]{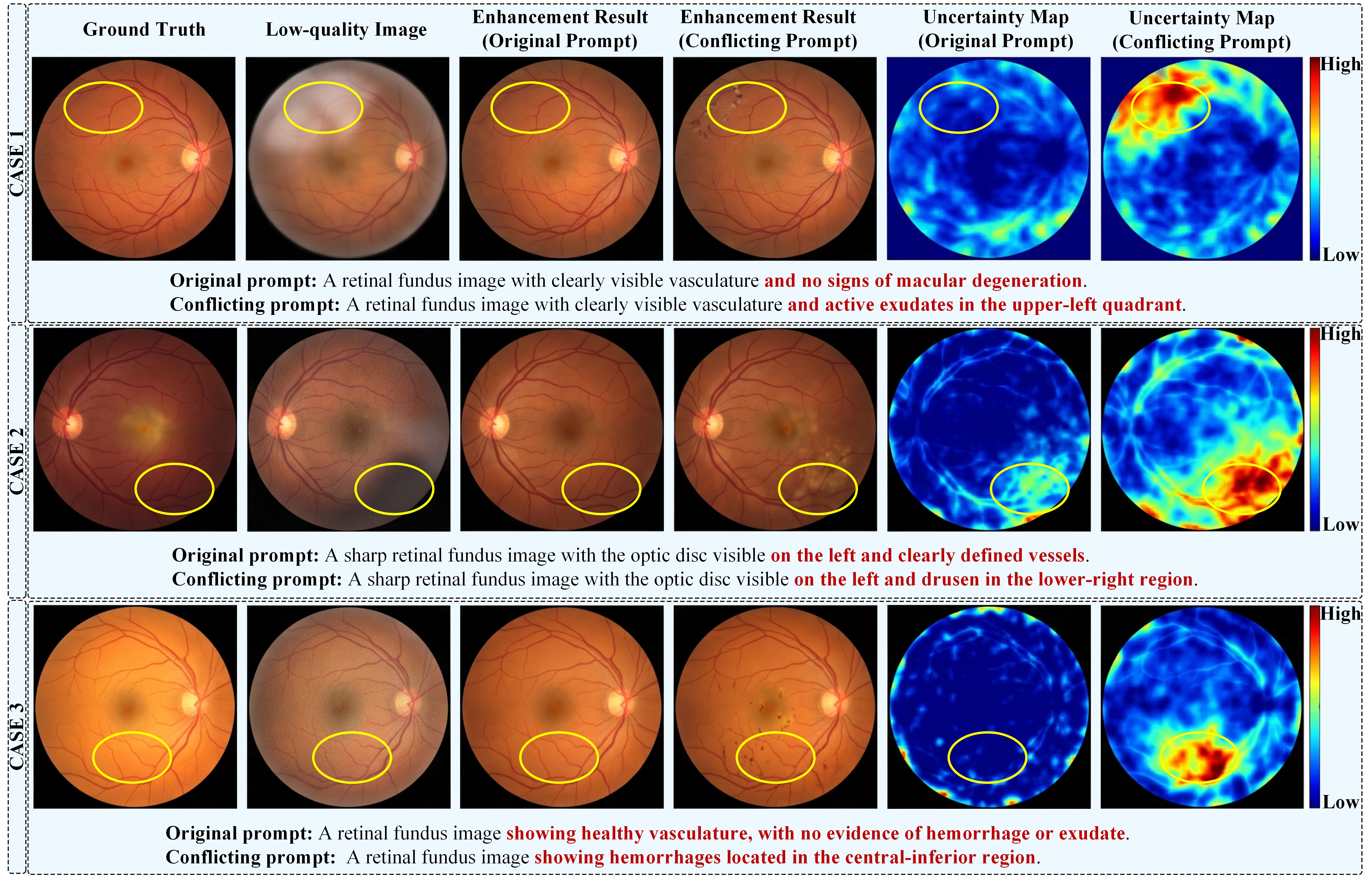}
\caption{
Uncertainty response to conflicting prompts. Conflicting descriptions increase displayed uncertainty in the highlighted regions, flagging content affected by unreliable textual guidance.
}
\label{fig:prompt-conflict}
\end{figure}

Clinical prompts may contain inaccurate descriptions, making it important to recognize when textual guidance compromises enhancement reliability. Figure~\ref{fig:prompt-conflict} compares outputs obtained from the same image under original and conflicting prompts. Across the three cases, the conflicting descriptions are accompanied by higher displayed uncertainty in the targeted regions. The spatial response follows different prompt locations, illustrating the ability of EU-Fusion to flag regions affected by unreliable guidance.

The advantage is particularly relevant when conflicting prompts introduce local artifacts: these changes are accompanied by an uncertainty signal that draws attention to the affected content. EU-Fusion therefore provides a mechanism for identifying potentially misleading enhancement results, rather than leaving their reliability to visual inspection alone. The examples demonstrate conflict-sensitive uncertainty reporting, although they do not imply complete suppression of prompt-induced artifacts.

\subsection{Output Stability under Free-Form Clinical Descriptions}
\label{sec:free-form}

\begin{figure}[t]
\centering
\includegraphics[width=\linewidth]{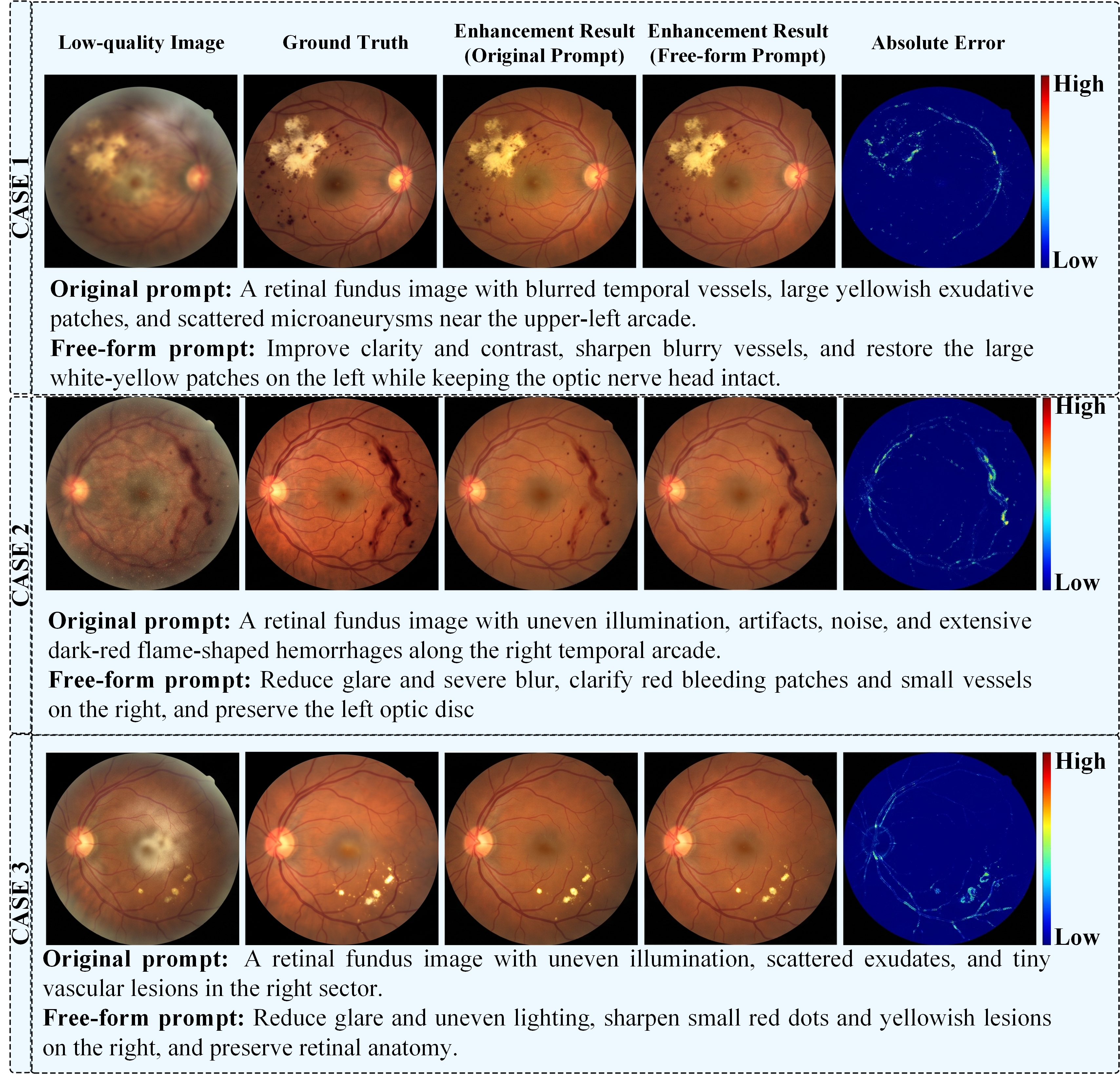}
\caption{
Output stability under free-form descriptions. EU-Fusion produces broadly consistent enhancements under alternative prompts, with output differences concentrated in local regions.
}
\label{fig:freeform}
\end{figure}

Clinical descriptions naturally vary in wording,
specificity, and emphasis. Figure~\ref{fig:freeform}
examines whether EU-Fusion maintains consistent
enhancement when the original prompts are replaced
with free-form descriptions, without additional
fine-tuning. Across the displayed cases, EU-Fusion
preserves broadly consistent illumination, major
vascular structures, and prominent lesion appearance
despite these variations. This consistency indicates
that its enhancement behavior extends beyond a
single prompt template.

The absolute output-difference maps show that the
resulting changes are largely localized, with much
of the image remaining comparatively stable.
Together, these observations highlight the flexibility
of EU-Fusion in accommodating alternative clinical
descriptions while maintaining consistent global
appearance and key retinal details. Such flexibility
is valuable when clinical guidance is expressed in
different ways. Since the prompt pairs vary in both
wording and information content, these results
support tolerance to practical description variation,
rather than strict invariance to synonymous phrasing.

\FloatBarrier
\section{Conclusion}\label{sec:5}
We presented EU-Fusion, a clinical-prompt-guided fundus enhancement framework that jointly improves image quality and estimates pixel-wise uncertainty. By combining evidential modeling with uncertainty-aware cross-modal alignment and conflict-aware fusion, EU-Fusion integrates complementary visual and textual information while retaining prediction disagreement as an uncertainty signal. Experiments on EyeQ and DeepDRiD demonstrate improved enhancement quality and downstream diabetic retinopathy grading over the compared methods. Qualitative analyses further show its ability to highlight unreliable regions and maintain broadly consistent outputs under alternative prompt descriptions. Future work will investigate uncertainty calibration and extend the framework to other ophthalmic imaging modalities.
\par
{\small
\bibliographystyle{ieeenat_fullname}
\bibliography{main}
}
\end{document}